\documentclass[11pt,twocolumn,letterpaper]{article}
\usepackage[letterpaper,top=0.85in,bottom=0.85in,left=0.8in,right=0.8in,columnsep=0.34in]{geometry}
\usepackage{times}
\usepackage{graphicx}
\usepackage{microtype}
\usepackage{float}
\usepackage{stfloats}
\usepackage{booktabs}
\usepackage{adjustbox}
\usepackage{amsmath,amssymb}
\usepackage[dvipsnames]{xcolor}
\usepackage[numbers,square,sort&compress]{natbib}
\usepackage[format=plain,labelformat=simple,labelsep=period,font=small,skip=8pt]{caption}
\usepackage{subcaption}
\usepackage[hyphens]{url}
\usepackage[shortlabels,inline]{enumitem}
\usepackage{xspace}
\usepackage{amsfonts,bm}
\definecolor{linkblue}{rgb}{0.21,0.49,0.74}
\usepackage[breaklinks,colorlinks,allcolors=linkblue]{hyperref}

\newcommand{\ModelName}{\textbf{IntentRecall}}

\date{}
\title{\bfseries IntentRecall: Grounding Instructions in Pixels and Paths through Revisable Memory}
\author{\href{mailto:apayande@gmu.edu}{Amirreza Payandeh}\textsuperscript{1}, \href{mailto:acard@gmu.edu}{Alexandyr T Card}\textsuperscript{1,*}, \href{mailto:apokhre@gmu.edu}{Anuj Pokhrel}\textsuperscript{1,*}\\
\href{mailto:mmondal3@gmu.edu}{Mohammad Safwan Mondal}\textsuperscript{1}, \href{mailto:sp@informatik.uni-kiel.de}{Soren Pirk}\textsuperscript{2}, \href{mailto:xiao@gmu.edu}{Xuesu Xiao}\textsuperscript{1}\\[3pt]
{\normalsize \textsuperscript{1}George Mason University \quad \textsuperscript{2}Kiel University}\\
{\small \textsuperscript{*}Equal contribution as second authors.\quad \href{https://github.com/Amir-pyh/IntentRecall}{Code}}}

\newcommand{\IntentRecallTeaser}{\begin{minipage}{\textwidth}
    \centering
    \makebox[\textwidth][c]{\includegraphics[width=1.05\textwidth]{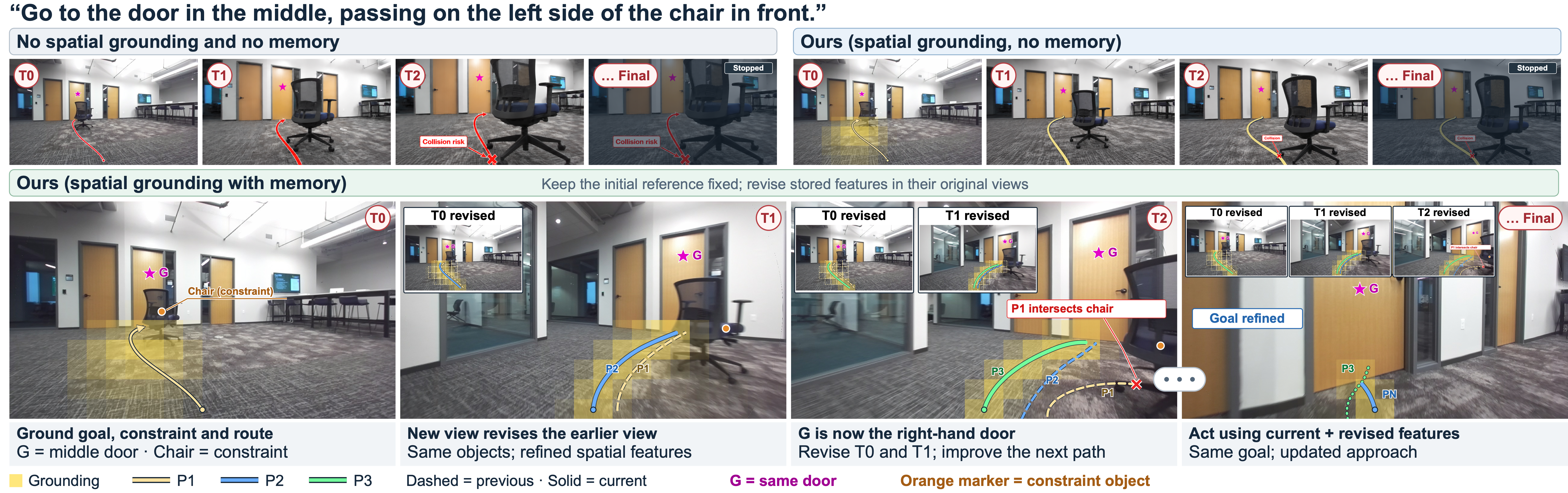}}\par
    \captionsetup{hypcap=false}
    \captionof{figure}{\textbf{Instruction grounding and retrospective revision.} 
Initially, instruction features extracted from the backbone query the image features to form $Q_0$, thereby grounding instruction-relevant pixels. For each new observation, the backbone's vision encoder (approximately 100M parameters) extracts image features. A stored copy of $Q_0$ queries these features and is revised to $Q_0^*$. The new image features then query the revised memory $Q_0^*$ to construct $Q_1$. This process repeats, refining historical grounding and guiding subsequent trajectories.}
    \label{fig:initial_reference}
  \end{minipage}\par\vspace{9pt}}

\makeatletter
\g@addto@macro\@maketitle{\IntentRecallTeaser}
\makeatother

\begin{document}
\maketitle
\raggedbottom

\begin{abstract}
Instruction following in embodied navigation requires connecting linguistic intent with visual observations and executable actions through spatial grounding and temporal context. As the robot moves, new observations provide spatial evidence to refine earlier interpretations while preserving spatial references defined relative to the initial observation. This requires revising earlier spatial interpretations rather than simply accumulating observations. We introduce IntentRecall, a navigation framework that couples instruction-conditioned spatial grounding with retrospective memory revision. The model learns spatial features through image-space heatmap supervision and uses these same features to condition a flow-matching action expert for trajectory generation. A pose-aware gated memory uses new visual evidence and relative robot motion to revise historical spatial features anchored to their original observations. A lightweight image encoder processes new observations to provide visual features for memory revision. Current and revised historical features jointly condition subsequent trajectory predictions. With approximately 1B parameters, IntentRecall enables real-time navigation and exceeds the best evaluated baseline’s success rate by over 26 percentage points in simulation and 15 in real-world trials.
\end{abstract}

\section{Introduction}

Grounding navigation instructions that require reaching a goal in a particular way demands fine-grained spatial reasoning about the route itself. Consider the instruction, ``Go to the middle door, passing on the left side of the chair in front'' (Figure~\ref{fig:initial_reference}).  These spatial references are defined by the robot's initial observation. As the robot moves, the same door may appear on the right, and the region corresponding to passing left of the chair may shift within the image. Nevertheless, the intended destination and instruction-relevant passage region must remain consistent across viewpoints. New observations can refine the estimated location and extent of this region, revealing distances, passage widths, and obstacle clearance that were uncertain in the initial view. The robot must therefore preserve the identity and spatial meaning of the instructed goal and route regions while updating their grounding and refining its trajectory as new evidence becomes available. This setting introduces three requirements: \textbf{(1) Instruction-conditioned grounding:} the robot must identify routes that reach the destination while satisfying the spatial constraints at each state. \textbf{(2) Consistent spatial references:} the robot must interpret the instruction relative to its initial viewpoint as it moves. \textbf{(3) Revision through new evidence:} it must use later observations to refine earlier interpretations of object relationships, passage widths, and obstacle clearance. Together, these requirements call for a mechanism that preserves instruction-relevant spatial relationships across viewpoints and revises earlier interpretations as new evidence becomes available.

Recent approaches have explored complementary ways of connecting visual understanding, temporal context, and robot action. Spatial grounding methods use pixel goals, image-space paths, or heatmaps to guide motion generation~\cite{dualvln,hamster,beyondwaypoints}. Temporal modeling methods store, compress, and retrieve historical observations to support decisions beyond the current view~\cite{streamvln,memoryvla}. Other approaches refine persistent spatial memories, reconstruct previously observed landmarks, or revise symbolic task conclusions when their supporting evidence changes~\cite{soma,dualanchoring,remm}. Our focus is a specific form of retrospective revision: updating instruction-conditioned spatial features associated with earlier observations while keeping their spatial predictions expressed in the original image coordinates. 
Cognitive neuroscience suggests that human memory supports the reinterpretation of past experiences as new information becomes available~\cite{zadbood2022neural}. Moreover, studies of human navigation show that gaze is directed toward locations along the upcoming walking path, supporting prospective route planning and foot placement~\cite{matthis2018gaze}. These findings motivate a question for instruction-conditioned navigation: \emph{How can a robot use later visual evidence to revise its interpretation of earlier observations while preserving their original spatial references?} We hypothesize that updating historical spatial representations as new evidence arrives can improve the grounding used for subsequent navigation decisions. Inspired by this perspective, we couple instruction-conditioned spatial grounding with retrospective memory revision.

We introduce \ModelName{}, a navigation framework built around three components: instruction-conditioned spatial grounding, retrospective spatial memory, and memory-conditioned trajectory generation. Given an image and a navigation instruction, the model constructs spatial features supervised through image-space heatmaps. These same features condition a flow-matching action expert that generates continuous trajectories, connecting the learned spatial representation to executable motion. As new observations arrive, a pose-aware memory mechanism incorporates visual evidence and relative robot motion to update historical spatial features. The updated representations remain associated with their original observations, allowing their spatial interpretation to be refined across viewpoints. Current spatial features and revised historical features then jointly condition subsequent trajectory predictions. This design couples spatial grounding with an evolving memory of the route, enabling new evidence to influence both the interpretation of past views and the generation of future motion. We evaluate IntentRecall, trained exclusively on simulated data, against state-of-the-art baselines in both simulation and real-world experiments. Our ablation study assesses how memory revision affects goal-reaching success, collision rate, and trajectory accuracy.

In summary, our main contributions are as follows:
\begin{itemize}
    \item \textbf{Instruction-conditioned spatial grounding.}
    We introduce a spatial representation learned through image-space
    heatmap supervision and used to condition a flow-matching action
    expert, connecting spatial grounding with continuous trajectory
    generation.

    \item \textbf{Retrospective spatial memory.}
    We propose a pose-aware memory mechanism that revises historical
    spatial features using newly acquired visual evidence. These
    revisions preserve the association with earlier observations
    while informing subsequent trajectory predictions.

    \item \textbf{Empirical evaluation.}
    We evaluate \ModelName{} in held-out simulation scenes and 20 real-world
    scenarios spanning four instruction groups. The model achieves success rates of
    46.22\% in simulation and 65\% in the real world, exceeding the
    strongest evaluated baseline in each setting by over 26 percentage points in simulation
    and 15 percentage points in the real world. Revising the hidden states of earlier observations as new evidence arrives yields an approximately 22\% relative increase in success rate and a 34\% relative reduction in collision rate compared with the same model using cumulative memory without revision. This finding supports our central contribution of retrospective memory revision for instruction-conditioned navigation.
\end{itemize}

\begin{figure*}[!t]
\centering
\includegraphics[width=\textwidth]{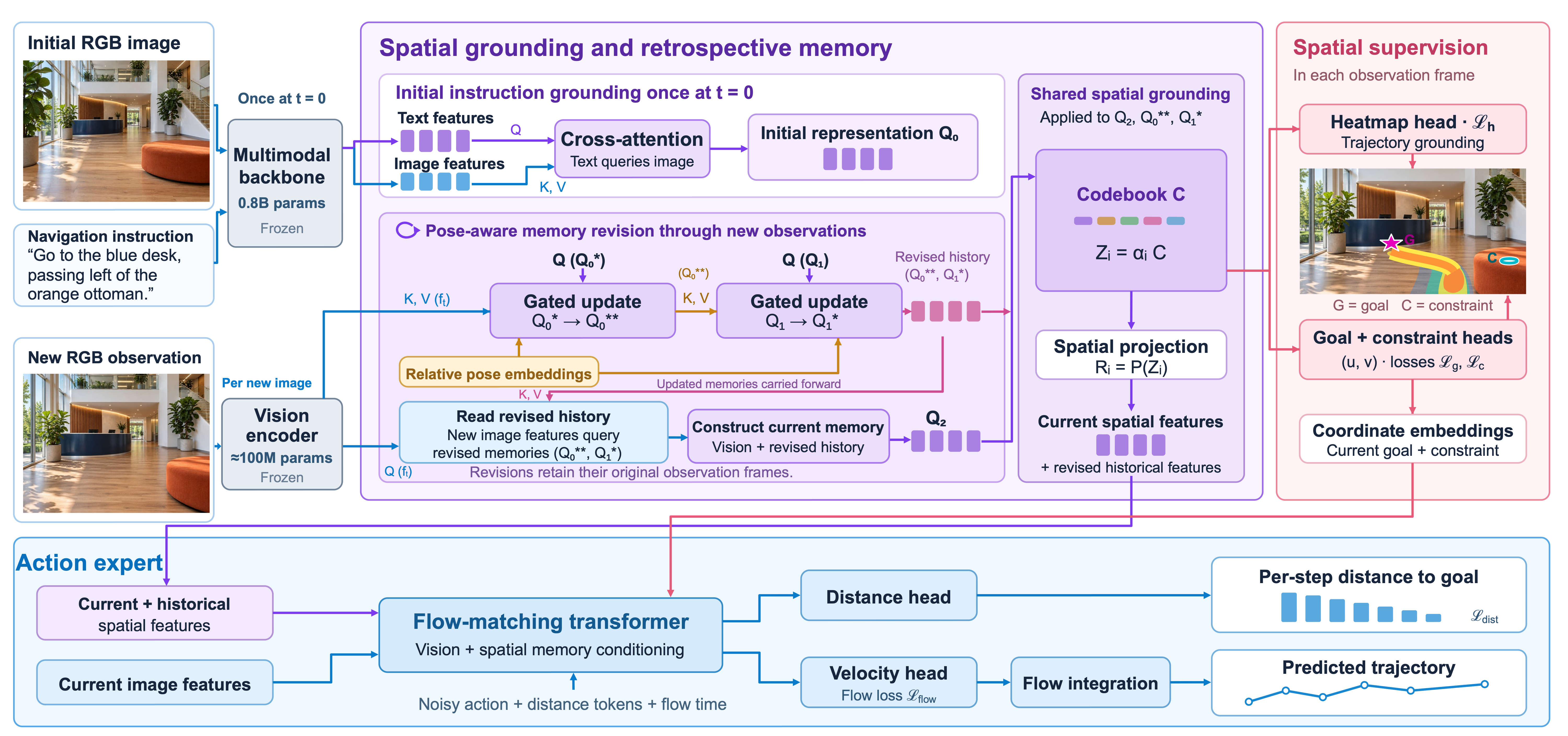}
\caption{\textbf{IntentRecall architecture.} The frozen 0.8B multimodal backbone encodes the instruction and initial image once, with text features querying image features to initialize $Q_0$. Each new image passes through the approximately 100M vision encoder. Pose-aware gated updates revise historical memories and construct the current memory. A shared soft codebook and projection provide spatial features for flow-matching trajectory generation and distance prediction. Goal, constraint, and heatmap heads provide spatial supervision, and $\mathcal L$ denotes training losses.}
\label{fig:memory_architecture}
\end{figure*}

\section{Related Work}
\label{sec:related_work}

Following instructions in embodied environments requires integrating spatial grounding and temporal context to connect linguistic intent with visual observations and executable actions. For navigation tasks, GELA~\cite{Cui_2023_ICCV} explicitly aligns instruction entities with visual landmarks, while VER~\cite{Liu_2024_CVPR} aggregates multi-view features into structured 3D representations of scene geometry and semantics. Temporal context is modeled through HAMT's hierarchical encoding of observation history~\cite{chen2021history}, HOP's history- and order-aware pre-training~\cite{Qiao_2022_CVPR}, and NaVid's video-based encoding of past and current observations for next-action prediction~\cite{zhang2024navid}. Bridging these directions, OVER-NAV~\cite{Zhao_2024_CVPR} combines open-vocabulary detection with structured memory to preserve instruction-relevant information across navigation tours. Our work focuses on the spatial representations used to generate instruction-conditioned trajectories and how those representations evolve as the robot gathers additional evidence.

\subsection{Spatial Grounding}

Several approaches connect language instructions to robot actions through image-space targets~\cite{dualvln,goal2pixel}. RoboPoint~\cite{yuan2024robopoint} predicts instruction-conditioned keypoint affordances for downstream navigation and manipulation. Goal2Pixel~\cite{goal2pixel} predicts a navigable image-space waypoint, which is back-projected using depth and camera geometry and executed through a local planner. DualVLN~\cite{dualvln} combines pixel-goal grounding with learned latent goal features that condition a continuous trajectory policy. Although point targets specify where to move, a target point alone does not explicitly describe the spatial constraints governing the approach. Richer representations have also been explored: HAMSTER~\cite{hamster} uses coarse image-space paths to guide a manipulation policy, while Beyond Waypoints~\cite{beyondwaypoints} predicts navigation and facing heatmaps for downstream planning. 
Our approach learns instruction-conditioned spatial features supervised through dense image-space heatmaps and directly uses these features to condition continuous trajectory generation. This formulation connects the spatial extent of the intended route in pixel space with trajectory prediction in the robot's local coordinate frame, while allowing the underlying spatial representations to be revised as new observations become available.

\subsection{Temporal Context}
Temporal modeling in instruction-following navigation addresses how spatial representations evolve as the robot gathers new visual evidence. StreamVLN~\cite{streamvln} compresses historical visual context, while MemoryVLA~\cite{memoryvla} retrieves and consolidates perceptual and cognitive features for action generation. Goal2Pixel~\cite{goal2pixel} stores visibility-selected historical observations, providing access to earlier views without explicitly revising their learned spatial representations. Other approaches introduce more structured memory updates. SOMA~\cite{soma} refines persistent spatial memory as new observations arrive, while Dual-Anchoring~\cite{dualanchoring} uses historical landmark reconstruction to preserve visual grounding. REMM maintains symbolic beliefs with explicit support dependencies, invalidating dependent conclusions when new evidence contradicts a supporting fact; its revision operates on structured task state rather than learned visual memory features~\citep{remm}. As new observations become available, a key challenge is how the robot can revise its interpretation of the instructed route and use those revisions to guide subsequent motion. Our approach addresses this challenge by retrospectively updating instruction-conditioned spatial features from earlier observations using new visual evidence and relative robot pose. Their spatial predictions remain expressed in the original image coordinates, while the updated features condition continuous trajectory generation.
\section{Problem Formulation}
\label{sec:problem}

We consider language-conditioned navigation from a sequence of egocentric observations. A natural-language instruction $x$ specifies a destination and may impose route preferences relative to objects or regions in the scene. For example, ``reach the door while staying close to the table'' and ``reach the door while keeping away from the table'' share a destination but require different approaches. The objective is to predict navigation trajectories that make progress toward the destination while respecting the specified route preferences. 
At observation step $t$, the robot receives an RGB image $I_t\in\mathbb{R}^{H\times W\times3}$ and relative robot motion. We denote its planar pose by $P_t\in\mathrm{SE}(2)$ and the relative transform between observations $i$ and $t$ by $\Delta P_{i\rightarrow t}$.
As new observations arrive, the robot updates its instruction-conditioned spatial memory $\mathcal{M}_t$ and predicts a short-horizon trajectory:
\begin{equation}
(I_t,x,\mathcal{M}_t)
\xrightarrow{\pi_\theta}
(\hat{\mathbf a}_{t,1},\ldots,\hat{\mathbf a}_{t,N}).
\nonumber
\end{equation}
Here, $N$ is the prediction horizon, and $\hat{\mathbf a}_{t,k}=(\hat x_{t,k},\hat y_{t,k},\hat\psi_{t,k})$ is the predicted planar pose at the $k$-th future step. All predicted poses are expressed in the robot's local coordinate frame at step $t$. The corresponding reference trajectory is denoted by $A_t^*\in\mathbb{R}^{N\times3}$.
\section{Method}
\label{sec:model}

\ModelName{} addresses this problem through three connected components: instruction-conditioned spatial grounding, retrospective spatial memory, and memory-conditioned trajectory generation. The grounding module learns spatial features with image-space supervision. The memory module revises features associated with earlier observations as new visual evidence becomes available. The action expert uses the current and revised historical features to generate a continuous trajectory (Figure~\ref{fig:memory_architecture}).

\subsection{Instruction-Conditioned Spatial Grounding}
\label{sec:spatial_grounding}

\begin{figure}[!htbp]
\centering
\includegraphics[width=\columnwidth]{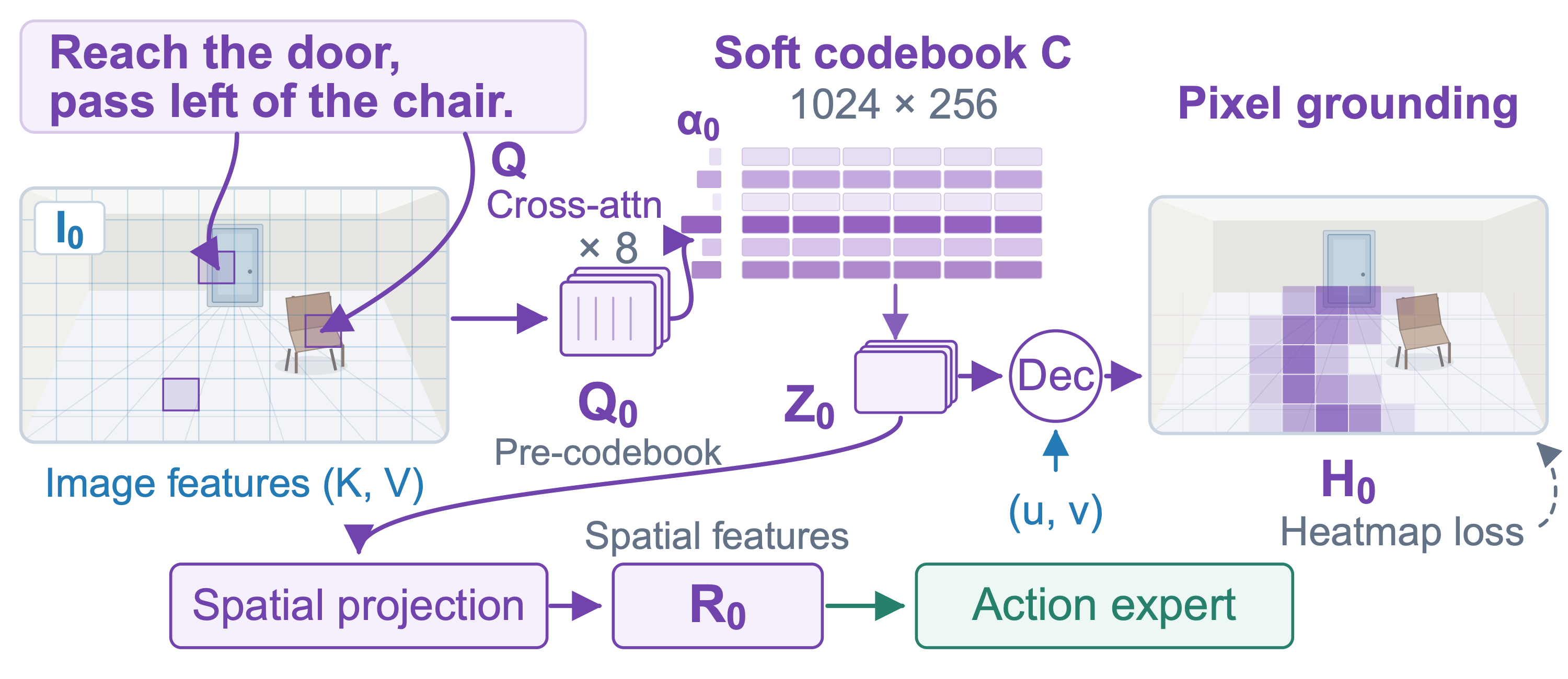}
\caption{Initial instruction-conditioned spatial grounding. Text features query image features (K, V) to produce $Q_0$. Soft assignments $\alpha_0$ over the shared codebook $C$ produce $Z_0$. A decoder predicts the trajectory heatmap $H_0$, while a spatial projection produces features $R_0$ for the action expert. Heatmap supervision grounds the shared representation in image pixels. }
\label{fig:grounding_codebook}
\end{figure}

This module learns instruction-conditioned spatial features through image-space supervision, identifying pixels relevant to the instruction. At the initial observation, the multimodal backbone (Qwen3.5-0.8B~\cite{qwen35}) encodes the instruction $x$ and the initial RGB image $I_0$ into text and image features. The text features act as attention queries, while the image features provide keys and values. Cross-attention produces the initial instruction-conditioned spatial representation $Q_0$, which captures visual information relevant to the requested destination and route constraints. Figure~\ref{fig:grounding_codebook} presents this initial grounding process.

Let $e_x$ denote the projected instruction features and $f_t$ the projected image features for observation $I_t$. The initial representation is
\begin{equation}
Q_0=\mathcal{G}(e_x,f_0),
\end{equation}
where $\mathcal{G}$ denotes the cross-attention grounding module.

We use a shared learnable codebook $C\in\mathbb{R}^{K\times d_c}$ containing $K=1{,}024$ feature vectors of dimension $d_c=256$. Each instruction-conditioned token in $Q_0$ is represented as a weighted combination of these vectors. The assignment is soft because it uses continuous weights rather than selecting a single entry. We first compute assignment weights $\alpha_0$ from $Q_0$, then combine the codebook entries to obtain $Z_0$:
\begin{equation}
\alpha_0 = \operatorname{softmax}\!\left(
\frac{f_{\mathrm{score}}(Q_0)}{\tau}
\right),
\qquad
Z_0 = \alpha_0 C.
\label{eq:soft_codebook}
\end{equation}
For each token in $Q_0$, $f_{\mathrm{score}}$ applies layer normalization followed by a learned linear projection to produce $K$ unnormalized assignment scores, one per codebook entry. Softmax converts these scores into weights over the entries, with temperature $\tau$ controlling the sharpness of the assignments. For $T$ input tokens, $\alpha_0\in\mathbb{R}^{T\times K}$ contains one distribution over entries per token, while $Z_0\in\mathbb{R}^{T\times d_c}$ contains the resulting continuous feature vectors. Thus, $Z_0$ is a sequence of vectors, not a probability distribution or a scalar, and is computed from $\alpha_0$ without feeding back into its calculation.

A learned pooling module decodes $Z_0$ into a trajectory heatmap, while separate prediction heads decode goal and constraint coordinates from the same codebook features. These predictions are supervised using image-space trajectory annotations and object bounding boxes, respectively.
A shared spatial projection maps the codebook features to $R_0=\mathcal{P}(Z_0)$, which conditions the action expert. The initial observation defines the spatial reference for subsequent observations, while stored copies of $Q_0$ are revised (Section~\ref{sec:spatial_memory}).

\subsection{Retrospective Spatial Memory}
\label{sec:spatial_memory}

Our central contribution is a recursive memory revision mechanism that updates the spatial representations of earlier observations as new visual evidence arrives. At each step, the current observation revises the stored history, and the revised representations become the memory carried forward to the next step. Each representation remains anchored to its original observation, preserving the spatial reference of its grounding, allowing its spatial interpretation to improve
while retaining the reference frame in which it was grounded.
The latest stored representation of the initial
observation queries the current image features $f_t$, and the resulting
update propagates through the remaining historical memories.
The current image features then query these revised memories
(updated spatial representations $Q_i$ of previous observations,
as described in Section~\ref{sec:spatial_grounding}); the
resulting information is used to construct the current spatial
representation $Q_t$. Updated historical representations replace their
previous versions, and $Q_t$ is appended to the memory for subsequent
steps. 

When $I_1$ arrives, $Q_0$ queries the new image features $f_1$
and updates to $Q_0^{*}$:
\begin{equation}
Q_0^{*}=\mathcal{B}(Q_0,f_1,e_{0\rightarrow1}),
\end{equation}
where $\mathcal{B}$ denotes the gated memory update detailed in
Section~\ref{sec:memory_gate}, and $e_{i\rightarrow j}$ encodes the relative robot pose from
observation $I_i$ to $I_j$.

In the reverse direction, $f_1$ (the new image features)
queries $Q_0^{*}$, and the resulting visual information $Q_1$ is constructed. This process repeats as new observations arrive: new visual evidence propagates through the stored memories, and the current image features query the revised history to construct $Q_t$. Each revised memory remains associated with its original image.

 For an earlier observation $I_i$, let $Q_i$ denote its original spatial representation. Pose-aware updates incorporate new visual evidence and relative robot motion, producing successive revisions $Q_i^{*}, Q_i^{**}, \ldots$. Each asterisk indicates an additional revision, while the subscript preserves the identity and index of the original observation. More generally, $Q_i^{(t)}$ denotes the representation after processing observations through step $t$. These updates refine the spatial interpretation of a historical view while keeping its predictions expressed in the image coordinates of $I_i$, allowing revisions to be visualized in the original view and used to condition subsequent trajectory predictions. Following Section~\ref{sec:spatial_grounding}, each newly constructed spatial representation $Q_t$ and each revised historical memory $Q_i^{(t)}$ receive the same types of spatial grounding supervision as $Q_0$ (trajectory heatmap prediction, goal localization, and constraint localization), with targets defined in their corresponding observation frames, $I_t$ and $I_i$, respectively.

\begin{figure}[!htbp]
\centering
\includegraphics[width=\columnwidth]{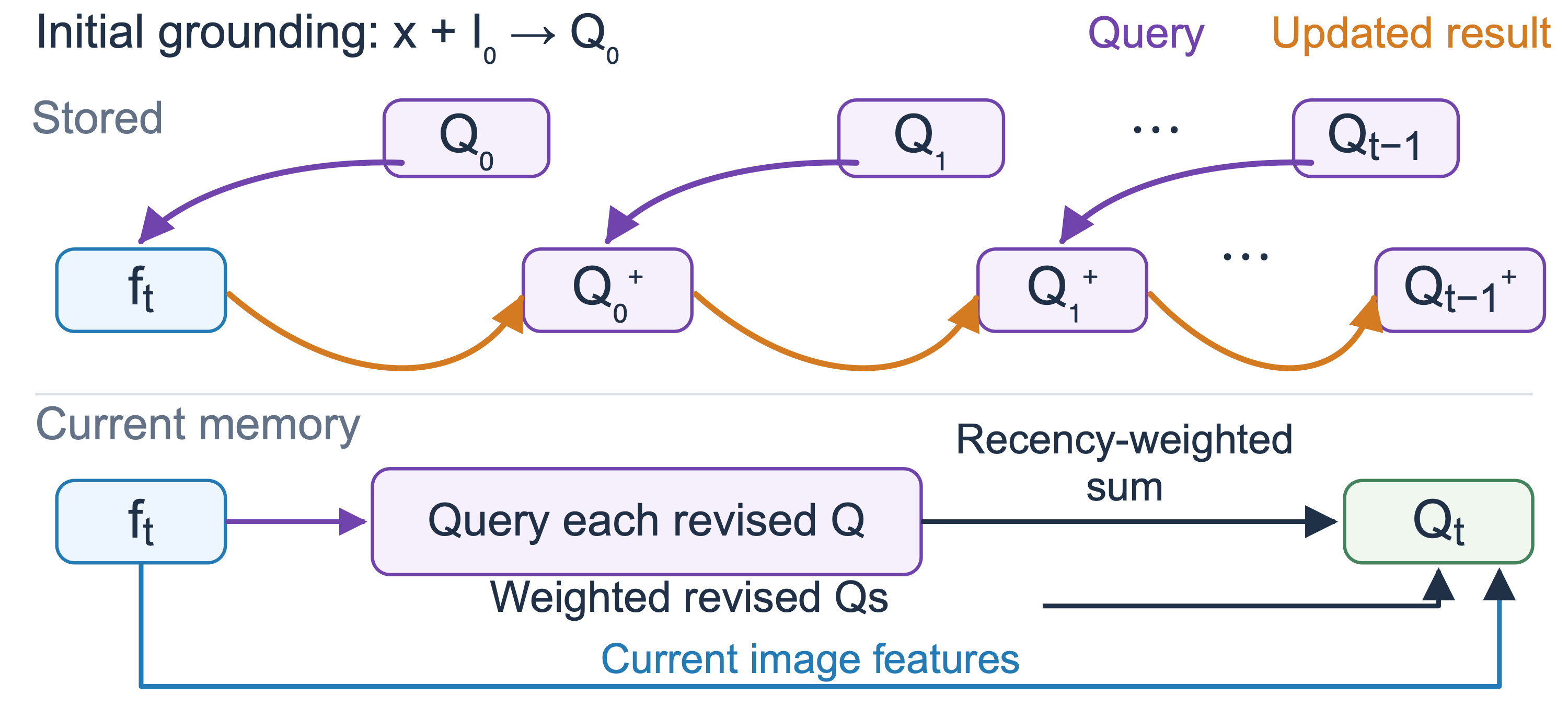}
\caption{Sequential memory update. Purple arrows show stored-memory queries; orange arrows propagate evidence from the current image features $f_t$ through successive gated updates. Revised history supports the current memory $Q_t$.}
\label{fig:memory_compact}
\end{figure}

The revised historical representations and the current representation $Q_t$ pass through the shared soft codebook and projection described in Section~\ref{sec:spatial_grounding}. The resulting spatial features form the memory inputs to the action expert, with each observation represented separately.

\subsection{Memory-Conditioned Trajectory Generation}
\label{sec:model_flow}
The action expert generates the next $N$ actions as a continuous trajectory using a flow-matching transformer~\cite{lipman2023flow}. Queries are derived from noisy action tokens conditioned on flow time and learned distance tokens. The keys and values come from current spatial features, revised historical spatial features, current image features, and embeddings of the predicted goal and constraint coordinates.

Furthermore, we retain the endpoint of the initially predicted trajectory as a goal reference and provide it as an additional conditioning token for subsequent trajectory predictions. At each observation, this endpoint is transformed into the robot's current coordinate frame using relative robot motion. This provides a consistent target as the viewpoint changes, helping the model preserve the intended goal while adapting its path to new visual evidence.

Earlier observations were acquired from different robot poses, so their features must be interpreted in relation to the current viewpoint. We use a learned gate to regulate the contribution of relative-pose information to each historical memory read, allowing the model to strengthen or suppress this contribution according to the retrieved content. Section~\ref{sec:memory_gate} details this mechanism.

For action queries, the historical memory read contributes 25\% of the cross-attention mixture. Current spatial features, current image features, and goal and constraint embeddings contribute 40\%, 25\%, 5\%, and 5\%, respectively. These coefficients combine separately normalized attention outputs. The decoder follows the backbone's language-transformer architecture~\cite{qwen35}, with cross-attention at every layer and self-attention every second layer. The self-attention mask allows action tokens to access auxiliary tokens, themselves, and preceding action tokens, while preventing distance tokens from reading noisy actions.

Trajectory generation is trained using conditional flow matching. Given a reference trajectory $A_t^*\in\mathbb R^{N\times3}$, Gaussian noise $\epsilon$ of the same shape, and flow time $s\in[0,1]$, the noisy trajectory and target velocity are
\begin{equation}
X_s=(1-s)A_t^*+s\epsilon,
\qquad U_s=\epsilon-A_t^*.
\label{eq:model_flow_path}
\end{equation}
The action head predicts a velocity field $V_\theta(X_s,s\mid\mathcal C_t)$, where $\mathcal C_t$ denotes the conditioning inputs. Training minimizes the squared error between predicted and target velocities over valid trajectory steps.

At inference, the model starts from Gaussian noise and performs ten Euler updates from $s=1$ toward $s=0$:
\begin{equation}
X_{s-\Delta s}=X_s-\Delta s\,V_\theta(X_s,s\mid\mathcal C_t).
\label{eq:model_flow_inference}
\end{equation}
The conditioning inputs remain fixed while the trajectory estimate and action queries change at each update. The final $X_0$ gives the predicted trajectory. A separate head maps distance-token states to nonnegative distance-to-goal predictions for the future steps.

\subsection{Gating Mechanisms}
\label{sec:memory_gate}
We use two learned gates: one controls updates to stored spatial representations, and the other controls how relative pose contributes when the action expert reads historical features.

\noindent\textbf{Updating stored representations.}
For a stored representation $Q$, pose-aware cross-attention retrieves new information $A$ from history. The relative-pose embedding $e$ helps determine how strongly this information updates $Q$:
\begin{align}
g^{B} &= \sigma\!\left(\operatorname{MLP}_{\mathrm{gate}}([Q,A,e])\right),\\
\Delta &= A+\operatorname{MLP}_{\mathrm{update}}(Q+A),\\
Q^{+} &= Q+g^{B}\odot\Delta.
\label{eq:bridge_gate}
\end{align}
Here, $\sigma$ is the sigmoid, brackets denote concatenation, and $\odot$ denotes elementwise multiplication. The gate and update MLPs have separate parameters and compute gate logits and feature corrections, respectively. Small gate values preserve stored features, while larger values allow stronger revisions. This operation corresponds to the ``Gated update'' boxes in Figure~\ref{fig:memory_architecture}.

\begin{figure}[H]
\centering
\resizebox{\columnwidth}{!}{\setlength{\unitlength}{1pt}\begin{picture}(260,105)
\sffamily\fontsize{8}{9}\selectfont
\put(0,96){\makebox(48,9){Memories}}
\put(63,96){\makebox(47,9){Separate attention}}
\put(170,96){\makebox(88,9){Recency weighting}}
\put(0,65){{\color[rgb]{0.92,0.96,0.94}\rule{48pt}{19pt}}}
\put(0,65){\framebox(48,19){}}
\put(5,69){\framebox(12,11){}}
\put(9,69){\line(0,1){11}}
\put(13,69){\line(0,1){11}}
\put(5,74.5){\line(1,0){12}}
\put(19,69){\makebox(27,11){$R_{0}^{(t)}$}}
\put(48,74.5){\vector(1,0){15}}
\put(63,65){{\color[rgb]{0.86,0.92,0.98}\rule{47pt}{19pt}}}
\put(63,65){\framebox(47,19){$\mathrm{Attn}(d,\cdot)$}}
\put(110,74.5){\vector(1,0){16}}
\put(132,74.5){\circle{12}}
\put(126,68.5){\makebox(12,12){$+$}}
\put(117,88){\makebox(30,7){\fontsize{6.5}{7}\selectfont gated pose}}
\put(132,88){\vector(0,-1){7.5}}
{\linethickness{0.45pt}
\put(138,74.5){\line(1,0){29}}
\qbezier(167,74.5)(184,74.5)(193,53)
\put(193,53){\vector(1,0){10}}
}
\put(142,80){\makebox(24,8){$w_{0}$}}
\put(0,37){{\color[rgb]{0.83,0.93,0.88}\rule{48pt}{19pt}}}
\put(0,37){\framebox(48,19){}}
\put(5,41){\framebox(12,11){}}
\put(9,41){\line(0,1){11}}
\put(13,41){\line(0,1){11}}
\put(5,46.5){\line(1,0){12}}
\put(19,41){\makebox(27,11){$R_{i}^{(t)}$}}
\put(48,46.5){\vector(1,0){15}}
\put(63,37){{\color[rgb]{0.86,0.92,0.98}\rule{47pt}{19pt}}}
\put(63,37){\framebox(47,19){$\mathrm{Attn}(d,\cdot)$}}
\put(110,46.5){\vector(1,0){16}}
\put(132,46.5){\circle{12}}
\put(126,40.5){\makebox(12,12){$+$}}
\put(117,60){\makebox(30,7){\fontsize{6.5}{7}\selectfont gated pose}}
\put(132,60){\vector(0,-1){7.5}}
{\linethickness{1pt}
\put(138,46.5){\line(1,0){29}}
\put(167,46.5){\vector(1,0){31}}
}
\put(142,52){\makebox(24,8){$w_{i}$}}
\put(0,9){{\color[rgb]{0.69,0.86,0.77}\rule{48pt}{19pt}}}
\put(0,9){\framebox(48,19){}}
\put(5,13){\framebox(12,11){}}
\put(9,13){\line(0,1){11}}
\put(13,13){\line(0,1){11}}
\put(5,18.5){\line(1,0){12}}
\put(19,13){\makebox(27,11){$R_{t-1}^{(t)}$}}
\put(48,18.5){\vector(1,0){15}}
\put(63,9){{\color[rgb]{0.86,0.92,0.98}\rule{47pt}{19pt}}}
\put(63,9){\framebox(47,19){$\mathrm{Attn}(d,\cdot)$}}
\put(110,18.5){\vector(1,0){16}}
\put(132,18.5){\circle{12}}
\put(126,12.5){\makebox(12,12){$+$}}
\put(117,32){\makebox(30,7){\fontsize{6.5}{7}\selectfont gated pose}}
\put(132,32){\vector(0,-1){7.5}}
{\linethickness{1.7pt}
\put(138,18.5){\line(1,0){29}}
\qbezier(167,18.5)(184,18.5)(193,40)
\put(193,40){\vector(1,0){10}}
}
\put(142,24){\makebox(24,8){$w_{t-1}$}}
\put(209,46.5){\circle{22}}
\put(198,35.5){\makebox(22,22){\large$\Sigma$}}
\put(220,46.5){\vector(1,0){17}}
\put(238,40.5){\makebox(22,12){$m_t^\ell$}}
\put(190,67){\makebox(50,9){$w_{i,t}\propto 3^i$}}
\put(171,3){\makebox(89,9){\fontsize{7}{8}\selectfont Thicker = more recent}}
\end{picture}}
\caption{Historical memory read. Shared decoder queries $d$ read each revised memory separately. Gated pose terms are added before aggregation; thicker arrows indicate larger weights for newer memories.}
\label{fig:memory_read}
\end{figure}
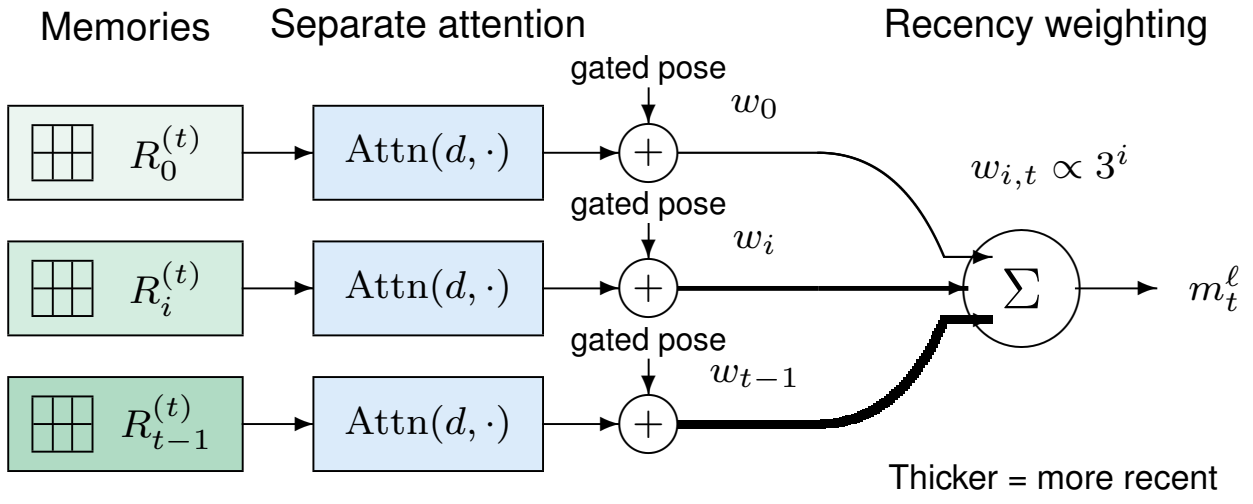

\noindent\textbf{Reading historical features.}
At each decoder layer $\ell$, queries $d_t^\ell$ attend separately to each historical memory, with attention normalized independently within that memory:
\begin{equation}
a_{i,t}^{\ell}=\operatorname{Attn}_{\ell}\!\left(d_t^\ell,R_i^{(t)}\right).
\end{equation}
The action expert uses a separate gate to incorporate relative pose into each historical memory read. At decoder layer $\ell$, retrieved features $a^\ell_{i,t}$ and relative-pose embedding $e_{i\rightarrow t}$ determine
\begin{equation}
g_{i,t}^{E,\ell}=\sigma\!\left(
\operatorname{MLP}_E^\ell([a_{i,t}^\ell,e_{i\rightarrow t}])\right).
\label{eq:expert_pose_gate}
\end{equation}
A projected relative-pose embedding is then modulated by a learned gate and added to the corresponding attention output. The resulting outputs are combined to form the historical memory read:
\begin{align}
m_t^\ell &= \sum_{i\in\mathcal H_t}w_{i,t}
\left[a_{i,t}^\ell+g_{i,t}^{E,\ell}\odot\mathcal P_e^\ell(e_{i\rightarrow t})\right],
\label{eq:decoder_memory_read}\\
w_{i,t} &= \frac{3^i}{\sum_{j\in\mathcal H_t}3^j}.
\end{align}
Here, $\mathcal H_t$ contains valid earlier observations $i<t$. Newer memories receive greater weight, as illustrated in Figure~\ref{fig:memory_read}; when no history is available, $m_t^\ell=0$.

This operation informs trajectory generation without changing stored memories. The two gates have separate parameters.

\subsection{Training Objectives}
\label{sec:model_training}

Each training example pairs one instruction with eight consecutive recorded RGB observations and their robot poses from the same episode (stride one). The first observation initializes memory; subsequent observations recursively revise history and construct the current representation. Trajectory prediction and spatial grounding are supervised throughout, including revised historical representations. The objective is
\begin{equation}
\begin{aligned}
\mathcal{L}={}&\mathcal{L}_{\mathrm{flow}}+\mathcal{L}_{\mathrm{heatmap}}+10\mathcal{L}_{\mathrm{goal}}\\
&+10\mathcal{L}_{\mathrm{constraint}}+\mathcal{L}_{\mathrm{distance}}
\end{aligned}
\label{eq:training_objective}
\end{equation}
Here, $\mathcal{L}_{\mathrm{flow}}$ is the mean squared error on the target velocity in Eq.~\ref{eq:model_flow_path}, and $\mathcal{L}_{\mathrm{distance}}$ is a mean squared error on distance predictions. Heatmaps use soft-target cross-entropy. Goal and constraint losses penalize squared distance outside the annotated bounding box and squared distance to its center, with the latter weighted by two. Spatial supervision is applied after each valid observation using annotations in each memory's original image coordinates. Each loss is normalized over its valid supervision, excluding padded observations and unavailable labels. Ground-truth trajectories and spatial annotations are used only for supervision.
\paragraph{Implementation.}
We use a frozen Qwen3.5-0.8B backbone~\cite{qwen35}, comprising a 12-layer vision encoder and a 24-layer language model. The spatial grounding transformer has eight layers, hidden width 512, and eight attention heads. The action expert has 12 layers, hidden width 768, and feed-forward width 2048; its attention uses eight query heads and two key/value heads. Cross-attention is applied at every layer and self-attention every second layer. The shared codebook contains 1,024 entries of dimension 256. The model has approximately 195 million trainable parameters. We train with AdamW at a peak learning rate of $10^{-4}$ and an effective batch size of 512 sequences on four NVIDIA A100 GPUs. The evaluated model was trained for 13K optimizer steps.
\section{Dataset}
\label{sec:dataset_preparation}

We use the instruction-conditioned navigation dataset introduced in \emph{Land of Intent}, which provides navigation instructions specifying destinations and optional spatial constraints, egocentric RGB observations, reference trajectories, and spatial grounding annotations. The dataset provides grounded trajectory annotations generated by rendering the path directly in the simulator rather than plotting projected waypoints over the RGB image. This preserves camera perspective and scene occlusions, providing supervision aligned with the visible scene.

We train \ModelName{} on approximately 100k instruction--trajectory pairs from $168$ unique scenes, together with around 700k corresponding future RGB observations and their robot poses. These observation sequences enable the retrospective memory module to incorporate new visual evidence and revise representations of earlier views. Training and evaluation use disjoint scenes.

\section{Experiments}
\label{sec:experiments}

We evaluate instruction-conditioned navigation in simulation and the real world using goal-reaching success, with additional navigation and trajectory metrics in simulation.
We use the scene-disjoint training and evaluation splits described in Section~\ref{sec:dataset_preparation}. We compare against CAST~\cite{glossop2025cast}, OmniVLA~\cite{hirose2026omnivla}, DualVLN~\cite{dualvln}, and TIC-VLA~\cite{huang2026ticvla}, using released checkpoints with model-specific preprocessing and action conversion. CAST, OmniVLA, and DualVLN explicitly target generalizable navigation~\cite{glossop2025cast,hirose2026omnivla,dualvln}, motivating evaluation of their released checkpoints on our benchmark. Across both evaluations, we aim to match each baseline's original execution settings as closely as possible using its publicly available implementation.

\subsection{Simulation Evaluation}
\label{sec:simulation_evaluation}

We evaluate navigation on $5{,}000$ instruction-conditioned episodes spanning nine navigation task categories across $25$ held-out unique indoor scenes from Land of Intent~\cite{miao2026towards,InteriorGS2025} using NVIDIA Isaac Sim~\cite{isaacsim}. Each episode uses the dataset's initial robot pose, instruction, and reference trajectory. IntentRecall predicts and executes trajectories using live RGB observations, the instruction, and relative robot motion, revising its memory as new observations arrive.
Success rate (SR) is the percentage of episodes in which the robot reaches within $0.3$\,m of the reference goal. Collision rate (CR) is the percentage of episodes in which the robot attempts to move into an obstacle. Euclidean navigation error (NE) is the distance between the final robot position and the reference goal, reported in meters. Average displacement error (ADE) measures mean positional deviation from the instruction-conditioned reference trajectory after alignment by distance traveled, in meters. We also report success weighted by path length (SPL) on a 0--1 scale.

\begin{table}[!t]
\centering
\caption{Simulation comparison on the held-out benchmark. NE is Euclidean. ADE is in meters, and SR and CR are percentages.}
\label{tab:simulation_results}
\begingroup
\setlength{\tabcolsep}{3pt}
\small
\resizebox{\columnwidth}{!}{\begin{tabular}{@{}lcccccc@{}}
\toprule
Model & VLM (B) & SR (\%) $\uparrow$ & NE (m) $\downarrow$ & SPL $\uparrow$ & ADE (m) $\downarrow$ & CR (\%) $\downarrow$ \\
\midrule
CAST~\cite{glossop2025cast} & 3.0 & 9.96 & 2.3488 & 0.0987 & 1.1083 & 89.64 \\
OmniVLA~\cite{hirose2026omnivla} & 7.5 & 18.86 & 1.6776 & 0.1886 & 0.7651 & 81.14 \\
DualVLN~\cite{dualvln} & 7.0 & 16.34 & 2.0812 & 0.1616 & 1.0743 & 3.90 \\
TIC-VLA~\cite{huang2026ticvla} & 1.0 & 19.37 & 2.3019 & 0.1923 & 1.1015 & 80.57 \\
\midrule
\ModelName{} & 0.8 & \textbf{46.22} & \textbf{0.7921} & \textbf{0.4542} & \textbf{0.3788} & 29.48 \\
\bottomrule
\end{tabular}}
\endgroup
\end{table}

\addtocounter{table}{2}
\begin{figure*}[!b]
\centering
\captionof{table}{Initial-frame route grounding. Improvement is the KL reduction (nats) or corridor-mass increase (percentage points, pp). SD describes paired episode-level improvements; the 95\% CI describes their mean (10,000 paired whole-scene bootstrap resamples).}
\label{tab:revision_grounding}
\begingroup
\setlength{\tabcolsep}{3pt}
\small
\resizebox{\textwidth}{!}{\begin{tabular}{@{}lcccccccc@{}}
\toprule
Metric & \shortstack{Revision\\disabled} & \shortstack{After final\\revision} & \shortstack{Mean\\improvement} & \shortstack{Episode-level\\SD} & \shortstack{95\% CI of\\mean improvement} & \shortstack{Improved\\(\%)} & \shortstack{Unchanged\\(\%)} & \shortstack{Worsened\\(\%)} \\
\midrule
GT route KL divergence $\downarrow$ & 0.7872 & \textbf{0.1355} & 0.6516 & 0.9804 & [0.6030, 0.7063] & 96.84 & 0.00 & 3.16 \\
GT route corridor mass (\%) $\uparrow$ & 13.58 & \textbf{20.94} & 7.3505 & 4.7180 & [7.1000, 7.6139] & 96.52 & 0.00 & 3.48 \\
\bottomrule
\end{tabular}}
\endgroup
\end{figure*}
\addtocounter{table}{-3}

\paragraph{Simulation results.}
Table~\ref{tab:simulation_results} compares \ModelName{} with four baselines. \ModelName{} achieves 46.22\% SR, exceeding TIC-VLA, the next-best baseline by success rate, by 26.85 percentage points. It also achieves the highest SPL (0.4542) and the lowest Euclidean NE (0.7921\,m). Its collision rate is 29.48\%, compared with TIC-VLA's 80.57\%; DualVLN has the lowest collision rate overall, at 3.90\%. 
This low rate may partly reflect premature completion decisions, as approximately 78\% of episodes ended with a model-issued STOP without reaching the goal, with an average executed path length of 4.51\,m.
Approximately 75\% of the evaluation episodes include spatial constraints specifying how to navigate, so goal reaching alone is insufficient to assess instruction-following success. \ModelName{} achieves an ADE of 0.3788\,m, 50.5\% lower than OmniVLA (0.7651\,m), the strongest baseline on this metric. This provides indirect evidence of improved adherence to instruction-conditioned reference routes. However, displacement error does not directly establish satisfaction of every instruction constraint.
These results support the combined grounding and memory framework; the ablation study isolates the contribution of retrospective revision.

\subsection{Real-World Evaluation}
\label{sec:real_world_evaluation}

\paragraph{Experimental Setup}
We evaluate each model over 20 trials spanning four instruction categories: goal only, pass left/right, stay close/avoid, and go between. Each category comprises five unique scene settings, with the same settings and instructions evaluated across all models. In our trials, DualVLN frequently required camera-tilt adjustments, consistent with its self-directed view-adjustment mechanism~\cite{dualvln}.

\paragraph{Navigation Results}
Table~\ref{tab:real_world_results} reports goal-reaching success rates as percentages for each instruction category. \ModelName{} achieves an overall real-world success rate of 65\%, improving over the next-best baseline, DualVLN (50\%), by 15 percentage points. Qualitatively, OmniVLA, CAST, and TIC-VLA struggled to follow the specified goals and spatial constraints, often continuing straight, particularly CAST. DualVLN showed effective obstacle avoidance in our trials, but did not consistently follow the navigation instructions.

\paragraph{Sim-to-real transfer.}
\ModelName{} is trained entirely on simulation data. Although the curated dataset provides supervision suited to instruction-conditioned navigation, its reference trajectories do not explicitly account for the deployed robot's dimensions and required clearance. In our trials, we observed that predicted trajectories generally reflected the instructions' intent, but some executions resulted in collisions due to insufficient clearance. Insufficient clearance is one observed failure mode, but these trials do not isolate its contribution from errors in instruction grounding, trajectory prediction, or execution.

\begin{table}[t]
\centering
\caption{Real-world goal-reaching success rates (SR $\uparrow$), expressed as percentages. Each model is evaluated over 20 trials, with five distinct scene settings in each of four instruction categories.}
\label{tab:real_world_results}
\begingroup
\setlength{\tabcolsep}{3pt}
\footnotesize
\resizebox{\columnwidth}{!}{\begin{tabular}{@{}lcccc@{}}
\toprule
Method & Goal only & Pass left/right & Stay close / Avoid & Go between \\
\midrule
CAST~\cite{glossop2025cast} & 60\% & 0\% & 0\% & 20\% \\
OmniVLA~\cite{hirose2026omnivla} & 40\% & 20\% & 20\% & 40\% \\
DualVLN~\cite{dualvln} & 60\% & 40\% & 40\% & \textbf{60\%} \\
TIC-VLA~\cite{huang2026ticvla} & 20\% & 0\% & 0\% & 20\% \\
\midrule
\ModelName{} (ours) & \textbf{80\%} & \textbf{60\%} & \textbf{80\%} & 40\% \\
\bottomrule
\end{tabular}}
\endgroup
\end{table}

\subsection{Ablation Study}
\label{sec:ablation_study}
Table~\ref{tab:component_ablations} compares the full model with the variant without memory revision. \textbf{Memory without revision} incorporates later observations while leaving stored spatial features unchanged. Both variants use the same architecture, parameter count, training settings, and supervision, including historical-frame losses with identical weights; the only difference is whether stored historical features are revised. 

\begin{table}[H]
\centering
\caption{Ablation results using the metrics in Table~\ref{tab:simulation_results}}
\label{tab:component_ablations}
\begingroup
\setlength{\tabcolsep}{3pt}
\footnotesize
\resizebox{\columnwidth}{!}{\begin{tabular}{@{}lccccc@{}}
\toprule
Variant & SR (\%) $\uparrow$ & NE (m) $\downarrow$ & SPL $\uparrow$ & ADE (m) $\downarrow$ & CR (\%) $\downarrow$ \\
\midrule
\ModelName{} (full) & \textbf{46.22} & \textbf{0.7921} & \textbf{0.4542} & \textbf{0.3788} & \textbf{29.48} \\
Memory without revision & 37.97 & 1.0100 & 0.3715 & 0.4480 & 44.77 \\
\bottomrule
\end{tabular}}
\endgroup
\end{table}

\addtocounter{table}{1}
\paragraph{Contribution of memory revision.}
Revising the hidden states of earlier observations as new evidence arrives yields an approximately 22\% relative increase in success rate and a 34\% relative reduction in collision rate compared with the memory-without-revision variant. Both configurations incorporate later observations; the comparison isolates the benefit of updating previously stored spatial representations. 
Table~\ref{tab:revision_grounding} compares initial-frame route heatmaps with revision disabled and after final revision against the same ground-truth annotations. We measure grounding quality using GT route KL divergence and heatmap probability mass within the GT route corridor. The improvement supports our hypothesis that later visual evidence can refine earlier instruction grounding and improve subsequent navigation decisions. It identifies retrospective revision as a contributor to performance beyond access to observation history.
\section{Conclusion and Limitations}
\label{sec:conclusion}
\label{sec:limitations}

\ModelName{} uses retrospective memory revision to guide instruction-conditioned navigation, exceeding the strongest evaluated baseline by over 26 percentage points in simulation and 15 in the real world. Compared with cumulative memory without revision, it achieves an approximately 22\% relative increase in success rate and a 34\% relative reduction in collision rate.

\ModelName{} depends on dataset quality: ambiguous instruction annotations and approximate reference routes can affect spatial grounding and trajectory learning.

Training processes observations sequentially, since each memory update depends on the preceding memory state. This dependency limits parallelization across observation steps and makes training on longer sequences more computationally demanding.

Evaluation covers one indoor robot setup, and success and collision rates do not fully capture route-preference adherence. Training only in simulation also limits real-world transfer. A predicted path may follow the instruction but leave too little room for the robot's body, leading to collisions. Accounting explicitly for robot dimensions and clearance is therefore needed, while other causes of transfer failure remain to be assessed. We do not claim to solve instruction-conditioned navigation or to provide a system ready for unrestricted deployment. Instead, we propose a promising approach that uses new visual evidence to revise earlier instruction-conditioned spatial representations and guide subsequent trajectory generation. Further work on robot-aware planning and broader physical evaluation is needed for reliable deployment.

\paragraph{Acknowledgments.}
This work has taken place in the RobotiXX Laboratory at George Mason University. RobotiXX research is supported by National Science Foundation (NSF, 2350352), Army Research Office (ARO, W911NF2320004, W911NF2520011), Army Ground Vehicle Systems Center (GVSC), Google DeepMind (GDM), Microsoft Research (MSR), Clearpath Robotics, FrodoBots Lab, Raytheon Technologies (RTX), Tangenta, 4-VA, Mason Innovation Exchange (MIX), Walmart, and AI BOKI Robotics. Part of computational resources were provided by the Hopper cluster
at George Mason University through the Office of Research
Computing. Research by the VCAI Lab was conducted under the RobOdin project, funded by the European Union through its Interreg Germany-Denmark funding program, with technical support provided by the Embodied AI Center at Kiel University.

{\small
\setlength{\bibsep}{3pt plus 1pt minus 1pt}

}
\end{document}